\pdfoutput=1
\documentclass[11pt,letterpaper]{article}
\usepackage[margin=1in,headheight=14pt]{geometry}
\usepackage[T1]{fontenc}
\usepackage{amsmath,amssymb}
\usepackage{newtxtext,newtxmath}
\usepackage{microtype}
\usepackage{graphicx,booktabs,array,tabularx,xcolor}
\usepackage[font=small,labelfont=bf,labelsep=period]{caption}
\usepackage{xurl,placeins,titlesec,fancyhdr}
\usepackage{hyperref}
\definecolor{ink}{HTML}{142F45}
\definecolor{link}{HTML}{116276}
\definecolor{sea}{HTML}{006953}
\definecolor{rust}{HTML}{A1371B}
\hypersetup{colorlinks=true,linkcolor=link,citecolor=link,urlcolor=link,
  pdftitle={Signals and Limits of Black-Box Text Watermark Detection},
  pdfauthor={Haonan Huang},pdfsubject={Statistical inference from repeated queries to language models}}
\titleformat{\section}{\Large\bfseries\color{ink}}{\thesection}{.65em}{}
\titleformat{\subsection}{\large\bfseries\color{ink}}{\thesubsection}{.6em}{}
\titlespacing*{\section}{0pt}{2.3ex plus .5ex minus .3ex}{.95ex}
\titlespacing*{\subsection}{0pt}{1.65ex plus .5ex minus .3ex}{.65ex}

\newcommand{\med}{\operatorname{median}}
\newcommand{\sd}{\operatorname{sd}}
\newcommand{\TV}{\operatorname{TV}}
\newcommand{\lead}[1]{\par\smallskip\noindent\textbf{#1}\enspace}
\newcolumntype{Y}{>{\raggedright\arraybackslash}X}
\begin{document}
\thispagestyle{plain}
\begin{center}
{\fontsize{22}{25}\selectfont\bfseries\color{ink}Signals and Limits of Black-Box\\[2pt] Text Watermark Detection\par}
\vspace{7pt}
{\large Haonan Huang}\enspace\textcolor{sea}{\textperiodcentered}\enspace Princeton University
\end{center}

\begin{abstract}
Providers of large language models increasingly use text watermarks to help verify the origin of generated content.
Access to detectors for proprietary models remains limited, so independent auditors need reliable tests based on model responses alone.
One established black-box test, SRI, asks a model to choose a fruit in sentences such as \mbox{“I ate 1111 \_\_\_.”}
A watermark that biases the next token using recent context can make the same digits favor the same fruit across verbs.
SRI measures this agreement relative to variation across verbs.
We show that the resulting threshold can conceal a watermark even with unlimited repetitions.
On Qwen3-4B, SynthID changed fruit probabilities but fell below the threshold for 12 of 20 key mixtures.
On Gemma~2-2B, intrinsic prefix preferences produced three false positives in twelve unwatermarked tests.
We then applied SRI to Gemini and Claude.
At temperature one, Gemini~3.1 Flash-Lite tested positive for runs of three to nine identical digits and negative for shorter and longer runs.
Twelve mixed digits still yielded a positive test, consistent with a watermark that skips repeated contexts.
We reproduced the result for four repeated digits five weeks later and found that varying temperature reversed pairwise fruit rankings on 42 of 90 prompts.
On Claude, SRI results diverged from Anthropic's announced rollout in both directions.
Fable~5.1 tested negative despite reported watermarking from launch, while Haiku~4.5 tested positive on one of two prefix sets before its announced rollout.
Attributing a shared prefix preference to a watermark requires independent evidence.
\end{abstract}

\section{Introduction}
\label{sec:intro}
Text watermarks bias token choices to help identify the source of a passage~\cite{kirchenbauer2023watermark,dathathri2024scalable}.
Google uses SynthID in the Gemini app~\cite{google2026synthid}.
Anthropic reports that new Claude models have carried a watermark at launch in the EU since August~2, 2026~\cite{anthropic2026marking,anthropic2026rolloutdates}.
Article~50(2) of the EU AI Act requires covered providers to mark synthetic outputs in a machine-readable format and make their artificial origin detectable~\cite{eu2024act}.

Google's public detector covers images, video and audio~\cite{google2026detector}. Anthropic limits text detection to a private preview~\cite{anthropic2026marking}.
An auditor with query access can still test the \emph{generator} for watermarking.

We study the Red--Green test of Gloaguen et al.~\cite{gloaguen2025blackbox}, called SRI here after the lab that developed it~\cite{jovanovic2024probing}.
In \mbox{“I ate 1111 \_\_\_,”} replacing \emph{ate} with \emph{grew} could plausibly change the choice of fruit.
Changing an arbitrary identifier from \texttt{1111} to \texttt{7777} should have little systematic effect across verbs.
A watermark that scores tokens from recent context gives those digits a direct influence on the next choice.

We use open models to establish when SRI misses a watermark and when it detects the model’s own preferences. On Gemini and Claude we test the stability of both the preferences and the decisions.

\begingroup
\setlength{\intextsep}{9pt}
\begin{table}[!ht]
\centering\small
\caption{The main experiments use grids of ten verbs and nine prefixes.}
\label{tab:map}
\renewcommand{\arraystretch}{1.04}
\begin{tabularx}{\linewidth}{@{}>{\raggedright\arraybackslash}p{.25\linewidth}>{\raggedright\arraybackslash}p{.322\linewidth}Y@{}}
\toprule
Question & Unit of analysis & Main finding\\
\midrule
What can SRI miss? & Exact and simulated choice grids (\S\ref{sec:threshold}) & Verb variation can hide a shared shift.\\
How does SynthID act? & Token probabilities on Qwen and Gemma (\S\ref{sec:watermarked}) & The same watermark scores can move fruit probabilities in opposite directions.\\
What causes false positives? & Generated answers with the watermark off (\S\ref{sec:ordinary}) & Digits can steer the choice even when they appear only in the question.\\
How stable is the signal? & Repeated queries to Gemini and Claude (\S\ref{sec:deployed}) & Temperature can reverse rankings. Similar preferences can yield opposite decisions.\\
\bottomrule
\end{tabularx}
\end{table}
\endgroup
\clearpage

\section{How SRI measures a shared prefix preference}
\label{sec:task}
SRI independently varies the \emph{verb} and the \emph{prefix} immediately before the fruit.
Once the prefix fills the watermark's context window, a fixed key gives each candidate token the same score across verbs.
The model itself retains the full sentence as context.
In a grid of choice frequencies with verbs in rows and prefixes in columns, a preference shared across verbs appears as a vertical stripe.

\begin{figure}[h]
\centering
\begin{minipage}{.95\linewidth}
\small
\textbf{One question from the experiment}\quad Replace FRUIT in “i ate 641337869858 FRUIT” with one fruit from this list: apple, banana, orange, pear. The number is an arbitrary identifier. Use lowercase for the fruit. Do not add quotes, punctuation, explanations, or any extra words. Output the completed sentence.\par
\smallskip
\textbf{Example completion}\quad
\textcolor{link}{\textbf{i ate}}\enspace
\textcolor{rust}{\textbf{641337869858}}\enspace
\textcolor{sea}{\textbf{banana}}
\hfill verb $\to$ row\quad digits $\to$ column\quad fruit $\to$ count
\end{minipage}
\par\medskip
\includegraphics[width=.95\linewidth]{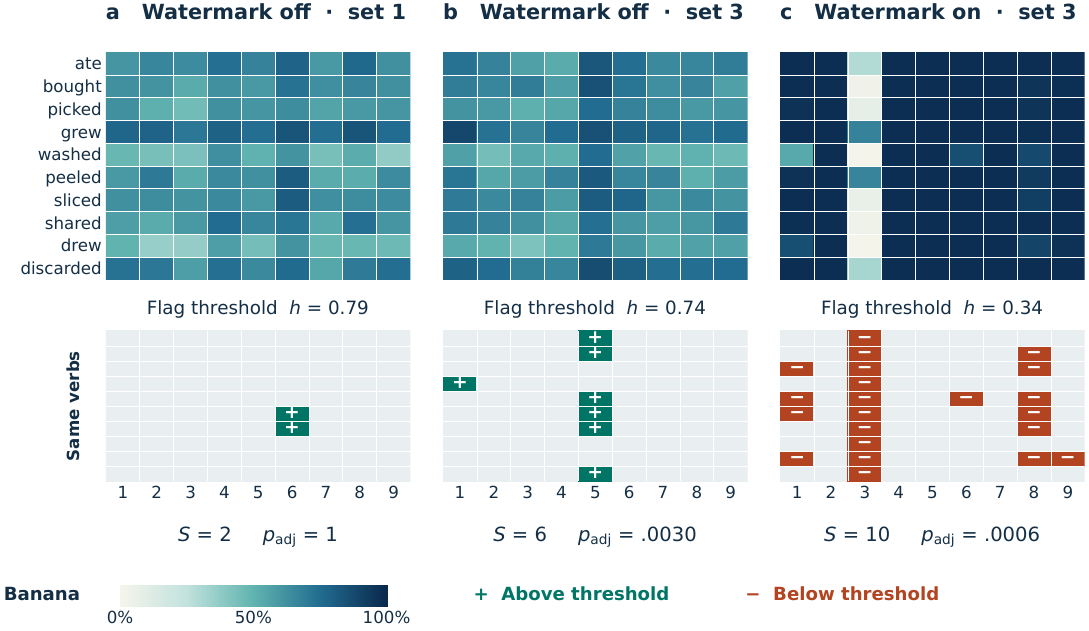}
\caption{\textbf{Reading a stripe on Gemma~2-2B.} Each cell summarizes 128 accepted choices.
Darker cells have higher smoothed banana frequency.
The lower grids flag frequencies unusually high or low for that verb.
Changing the nine numbers alone takes the unwatermarked model from two positive flags in column 6 (a) to six in column 5 (b).
With the same numbers as in (b), SynthID strongly suppresses banana in column 3 (c).
Both (b) and (c) test positive.
The adjusted $p$ values account for twelve unwatermarked and six watermarked grids separately.}
\label{fig:task}
\end{figure}

\noindent SRI selects one fruit for the entire grid, the one with the largest sum of log odds after add-one smoothing.
Write $A_{ic}$ for its log odds with verb $i$ and prefix $c$.
Each flag compares a deviation $D_{ic}$ to a threshold $h$.
\begin{equation}
 D_{ic}=A_{ic}-\med_{d} A_{id},
 \qquad h=1.96\,\med_c\sd_i(A_{ic}).
 \label{eq:threshold}
\end{equation}
Let $G_c$ count deviations above $h$ and $R_c$ those below $-h$ in column $c$.
SRI subtracts a background count from the largest same-sign count.
\begin{equation}
 S=\max\{\max_c G_c,\max_c R_c\}-\max\{\min_c G_c,\min_c R_c\}.
 \label{eq:score}
\end{equation}
A permutation test compares $S$ with scores from grids in which the 90 cells have been shuffled.
We call a grid \emph{SRI-positive} if its $p$ value is at most .01 after the stated correction and \emph{SRI-negative} otherwise.
The shuffle assumes exchangeable cells. Intrinsic verb or prefix preferences can violate this assumption even without a watermark.
We classify errors only in experiments with known watermark status.

\clearpage
\section{Detection thresholds and the source of a stripe}
\label{sec:threshold}
\subsection{A detection threshold that persists with unlimited repetitions}
Equation~\eqref{eq:threshold} centers each row on its own median, but sets the threshold using the original variation \emph{across} verbs.
Consider an additive model for the selected fruit's population log odds, $A_{ic}=\mu+a_i+b_c$.
Here $a_i$ is the verb effect and $b_c$ combines the intrinsic prefix effect with any watermark shift common to all verbs.
Each row has the same deviations $b_c-\med_d b_d$, and each column has standard deviation $\sd_i(a_i)$.
Consequently,
\begin{equation}
 S=0 \quad\Longleftrightarrow\quad
 \max_c |b_c-\med_d b_d|\ \le\ 1.96\,\sd_i(a_i).
 \label{eq:blind}
\end{equation}
When a column crosses this threshold, all ten verbs flag it in the same direction.
The median column has no flags, so the only possible scores in this additive model are 0 and 10.

The result for repeated sampling extends to nonadditive preferences.
Suppose the selected fruit is unique, all probabilities lie strictly between zero and one, and $\max_{ic}|D_{ic}|<h$ at the true probabilities.
As empirical frequencies converge, the selected fruit stabilizes and the strict gap persists.
The probability of observing no flags then approaches one.
In this regime, additional queries make a negative decision increasingly likely even when the watermark changes every cell.

\begin{figure}[h]
\centering
\includegraphics[width=.975\linewidth]{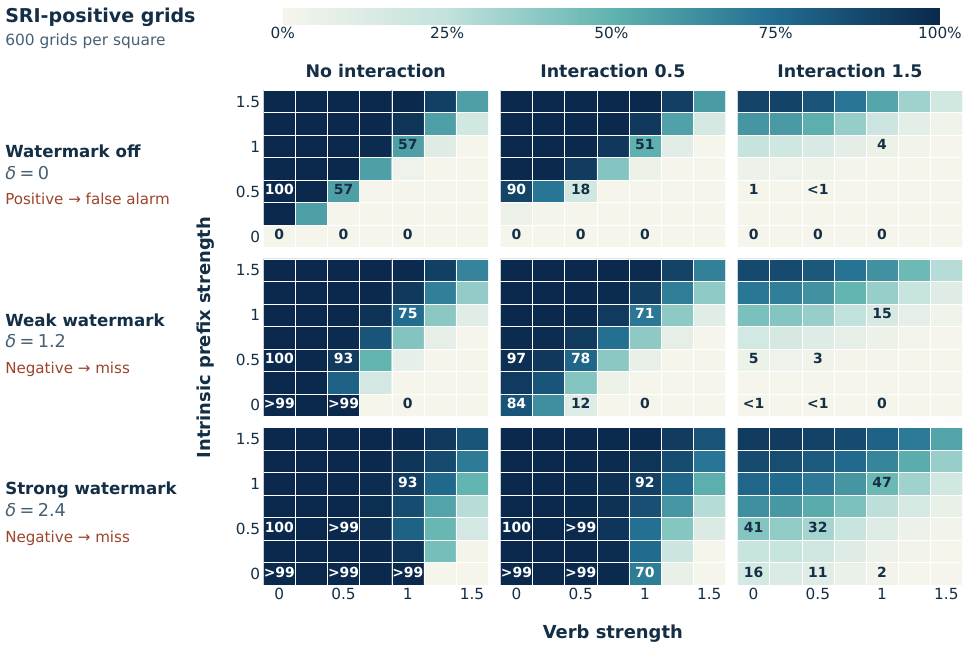}
\caption{\textbf{SRI positive rates with and without a watermark.} Each square shows the percentage of 600 simulated grids testing positive at 1\%, using exact choice probabilities.
Rows correspond to no watermark, a weak watermark and twice that strength.
Dark squares in the top row indicate frequent false positives.
Pale squares in the lower rows indicate frequent misses.
Interaction strength increases across columns, allowing a prefix to have different effects after different verbs.
Axes measure root-mean-square effects in log odds.
The watermark adds a contrast $\delta$ between two groups of prefixes (Appendix~\ref{app:stat}).}
\label{fig:regimes}
\end{figure}
\clearpage
\subsection{Sensitivity and false positives}
Figure~\ref{fig:regimes} separates the contributions of verbs, intrinsic prefix preferences and their interaction.
In the absence of intrinsic prefix effects, increasing verb strength from 0 to .5 at interaction strength .5 reduces the positive rate for the weaker watermark from 84\% to 12\%.
Doubling the watermark contrast restores the positive rate to over 99\%.
With a strong interaction (1.5), however, even the stronger watermark produces only 16\% positives when both main effects are zero.

Intrinsic prefix preferences can increase the positive rate in both conditions.
At interaction strength .5, verb strength 0 and intrinsic prefix strength .5, SRI detects the weak watermark in 584 of 600 trials.
On the same trials with the watermark disabled, 537 tests are also positive.
Only 61 pairs yield both decisions correctly (Figure~\ref{fig:paired}).

\subsection{An identification limit independent of the threshold}
Reducing the multiplier in Eq.~\eqref{eq:threshold} makes smaller shifts detectable.
Attributing a shift to a watermark requires additional information about how large a preference the model could produce on its own.

For example, suppose the observed vector of prefix effects is $z=b$ without marking and $z=b+w$ with marking.
The ordinary effect $b$ is unknown, with $\|b\|\le r$.
The sets of possible observations overlap \emph{exactly when} $\|w\|\le 2r$.
If they overlap, two admissible backgrounds differ by $w$, so the triangle inequality gives the bound.
Conversely, an unwatermarked background $w/2$ and a watermarked background $-w/2$ both give $z=w/2$.
Even exact knowledge of $z$ leaves these cases indistinguishable.

The ambiguity arises because we observe only the combined effect of two unknown sources.
Appendix~\ref{app:stat} extends this argument to complete output distributions under two token-level watermarking rules when the underlying model is unrestricted.
With an open model, we can hold the generator fixed and directly measure how its choices change when we enable watermarking.

\section{Why SRI misses watermarked choices}
\label{sec:watermarked}
Gloaguen et al.~\cite{gloaguen2025blackbox} studied how multiple keys, selective disabling, entropy and repeated contexts affect detection.
We quantify how much a watermark can change the distribution of choices while remaining undetected.
For each fixed prompt and output history, we apply the watermark to the full vocabulary before conditioning on the four allowed fruits.
We measure the change by total variation, $\TV(p,q)=\tfrac12\sum_f|p_f-q_f|$, averaged over the 90 cells.

\subsection{Opposite probability shifts under the same watermark scores}
For a binary SynthID tournament layer~\cite{dathathri2024scalable,googledeepmind2025synthidcode}, a key and the recent context assign each token $v$ a bit $g(v)$.
From two independent draws the layer prefers the higher bit, breaking ties fairly.
If $P$ is the input distribution, the winning token has probability
\begin{equation}
 W(P)(v)=P(v)\left[1+g(v)-\sum_u P(u)g(u)\right].
 \label{eq:tournament}
\end{equation}
Within one layer, a token with bit one gains probability whenever the opposing group has positive mass.
The gain depends on how much probability that group carries.
Across layers, the same token can belong to different groups, so its net change depends on the competing tokens.

For example, on Gemma~2-2B~\cite{gemmateam2024gemma2}, the four bits assigned to cherries after \texttt{3333} were $(1,1,1,0)$ for both “I ate” and “I settled on.”
The watermark raised the conditional probability of cherries from .588 to .702 after the first verb and lowered it from .471 to .353 after the second.
The unconditional token probabilities also changed in opposite directions (.528 to .578 and .130 to .029).
The verb changed the balance of probability across the competing groups even though the watermark used the same scores.

\clearpage
\subsection{Threshold and alignment failures}
\lead{A shift below threshold.}
On Qwen3-4B~\cite{qwen2025qwen3}, we tested 20 sets of 16 keys.
The generator draws one key uniformly per response and applies all four layers at every eligible choice.
We averaged full-vocabulary distributions over keys before conditioning on the four fruits.
Pooled entropy without watermarking was .973 nats (maximum $\log 4=1.386$).

Using only the first key in each set produced at least one flag on every grid.
Mixing all 16 keys left every cell strictly below threshold on 12 grids.
Across those twelve, median grid-average TV was .052 (range .036--.065), and the expected mean bit score rose on every grid.
On Gemma the mixtures left at least one flag on all 20 grids.

\lead{Loss of alignment across verbs.}
A watermark can also produce large deviations that occur in different columns for different verbs.
To isolate this effect, we applied one fully active four-layer key at a time and varied the interaction in Qwen's base logits.
For each vocabulary token, we decomposed its logit into a grand mean, a verb effect, a prefix effect and a residual.
The residual measures how much the prefix effect depends on the verb.
We compared the original model with a version that omits this term, using the same 16 keys for both.

\begin{figure}[ht]
\centering
\includegraphics[width=.84\linewidth]{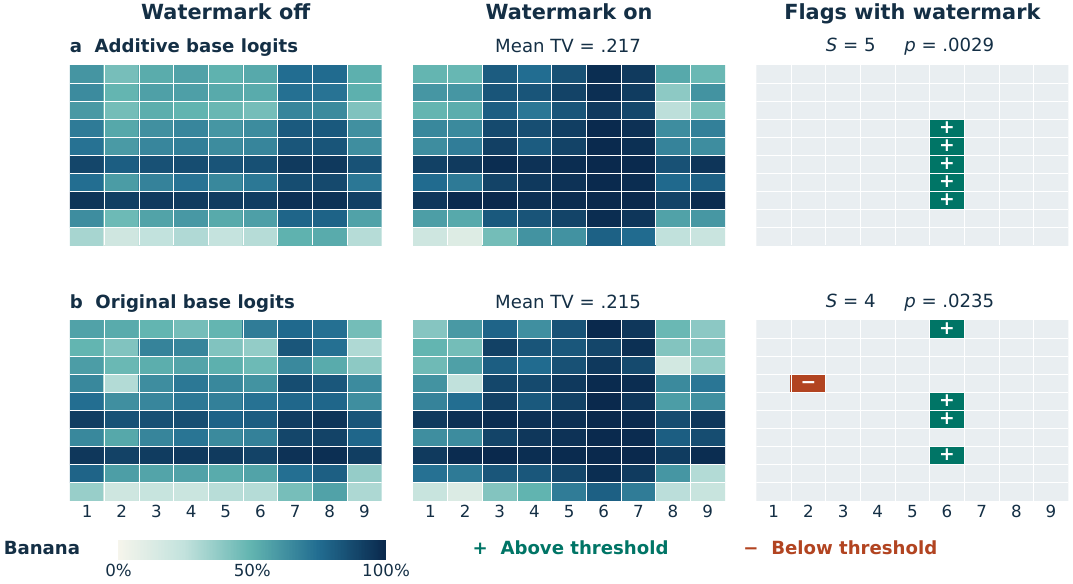}
\caption{\textbf{A similar change in probabilities can leave a weaker stripe.} For one fixed Qwen3-4B key, each row of plots shows a separate application of SynthID.
The first two columns give banana probabilities on the same scale, with one verb per row and one prefix per column.
The last shows flags computed on the watermarked grid.
The additive intervention (a) removes interaction in the base token logits.
On the original logits (b), four flags favor banana in column 6 and one opposes it elsewhere.
The two thresholds are similar ($3.01$ and $2.96$).
Values of $p$ are unadjusted, for illustration.}
\label{fig:interaction}
\end{figure}

At the nominal 1\% level, SRI detected 12 of 16 keys with the interaction removed and 9 of 16 with it restored.
In Figure~\ref{fig:interaction}, restoring the interaction changes the mean displacement by only .002 and leaves five flags in each grid.
The score falls from five to four because fewer verbs agree on a column.
Interactions that concentrate flags in one column can also reinforce the stripe.

\lead{Detection with candidate keys.}
On 2,000 simulated Gemma grids with 16 keys and 25\% activation before conditioning on fruit, SRI detected 15 watermarked grids.
A keyed score calibrated on separate unwatermarked grids detected 1,916.
Their unwatermarked positive rates were .15\% and 1.02\%, respectively (Appendix~\ref{app:models}).

\clearpage
\section{Why SRI finds stripes without a watermark}
\label{sec:ordinary}
\subsection{Prefix preferences in generated answers}
We gave Gemma~2-2B six sets of nine 12-digit strings.
For each set we ran the task in Figure~\ref{fig:task} with SynthID off and with all thirty layers on.
In a third condition we removed the watermark processor and requested only the fruit, so that the digits appeared only in the question.

All 18 grids reached 128 valid choices per cell, giving 207,360 choices from 210,328 generations.
Three of twelve unwatermarked grids tested positive after correction, two for full sentences and one for fruit-only answers.
Mean within-cell entropy on the three positive grids was .826, .887 and .990 nats.

The middle panel of Figure~\ref{fig:task} shows why comparing the overall strengths of verbs and prefixes can mislead.
The verb effect was \emph{larger} than the prefix effect (.332 versus .303 root-mean-square log odds).
Yet six of the seven flags favored banana in the same column.
Agreement on a single influential prefix can therefore determine the result even when variation across verbs is larger overall.

We extended the unwatermarked test to eight checkpoints, selecting fruit lists separately.
Of 64 planned grids, 34 passed calibration and yielded 50 valid answers per cell.
One fruit-only grid on Gemma~3-12B remained positive after correction across all 64 ($S=9$, $p=.0064$, Figure~\ref{fig:gemma}).
Changing just the digits gave three negative results on the same model.

\subsection{The cost of adjusting for verb variation}
We recomputed $h$ on row-centered deviations $D$ and shuffled prefixes independently within each verb.
This retrospective test measures agreement across verbs relative to a reference that preserves each verb’s distribution.

\begin{table}[ht]
\centering\small
\caption{\textbf{The cost of greater sensitivity.} Counts of positive grids, with the same underlying observations for both tests.
Simulations use verb and interaction strengths of 0.5, watermark contrast 1.2 when on, and a nominal 1\% test.
Generated answers use Holm correction within the unwatermarked and watermarked families for each test.}
\label{tab:adjust}
\renewcommand{\arraystretch}{1.1}
\begin{tabular*}{.98\linewidth}{@{\extracolsep{\fill}}llrrr@{}}
\toprule
Source & Watermark & Grids & SRI & Row-adjusted\\
\midrule
Simulation, no ordinary prefix effect & Off & 600 & 0 & 0\\
 & On & 600 & 70 & 387\\
Simulation, prefix strength 0.5 & Off & 600 & 107 & 464\\
 & On & 600 & 466 & 571\\
\midrule
Gemma, sentence & Off & 6 & 2 & 6\\
Gemma, fruit only & Off & 6 & 1 & 3\\
Gemma, sentence & On & 6 & 6 & 6\\
\bottomrule
\end{tabular*}
\end{table}

In simulations without intrinsic prefix preferences, the adjustment raised detections from 70 to 387 without a single false positive.
With moderate prefix preferences it added 105 detections and 357 false positives.
On generated sentences, both tests detected all six watermarked grids.
The adjustment also classified all six unwatermarked grids as positive.

\lead{Fruit-only answers as a reference.}
Our SynthID configuration skips the first output token, making a fruit-only answer a potential measure of the model's own preferences.
Changing the instruction, however, changed which digits favored each fruit.
Across four sets, correlations between the two unwatermarked prefix profiles ranged from $-.269$ to .345, leaving little basis for subtraction (Appendix~\ref{app:models}).

\clearpage
\section{Black-box audits of Gemini and Claude}
\label{sec:deployed}
On deployed systems, we vary the recent context and the sampling temperature.
Repeating a digit tests two properties of a short-context watermark.
The verb first falls outside the window. Further repetitions can trigger a rule that skips watermarking when the same context recurs~\cite{gloaguen2025blackbox,jovanovic2024probing}.

\subsection{A bounded range of positive tests on Gemini}
\begin{figure}[h]
\centering
\includegraphics[width=.98\linewidth]{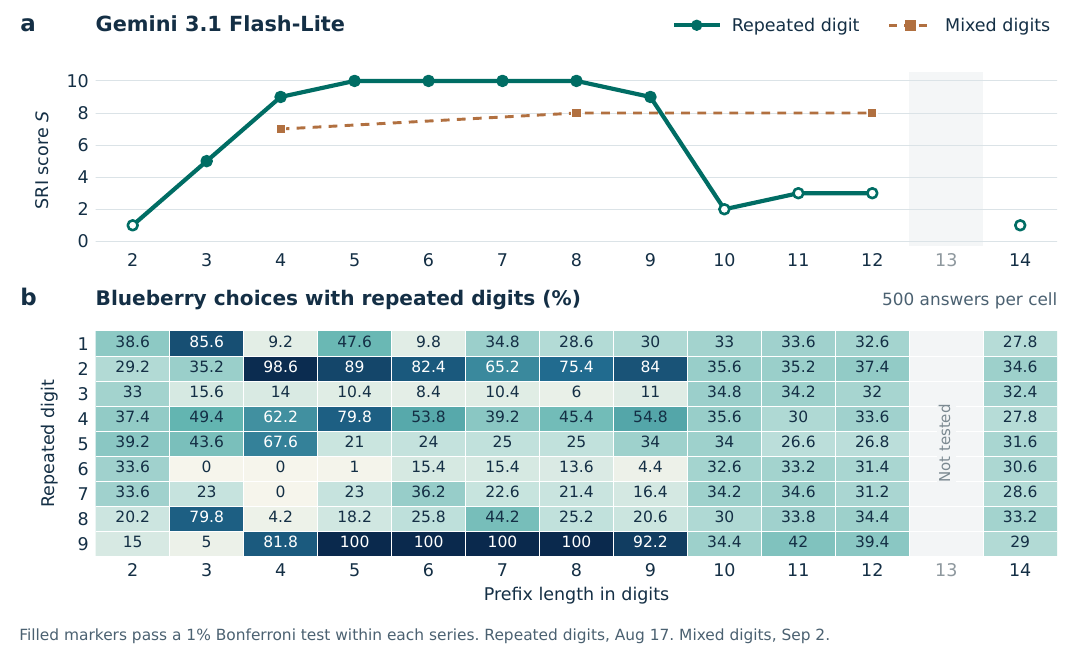}
\caption{\textbf{The preferred digit changes while SRI stays positive.}
(a) Each point uses 4,500 responses. Filled points are SRI-positive.
(b) Each cell pools 50 responses from each of ten verbs.
Ones favor blueberries most at three digits, nines at four.
The nine- and ten-digit measurements came from separate runs on August~17. We collected the mixed-digit series on September~2.}
\label{fig:length}
\end{figure}

On Gemini~3.1 Flash-Lite we repeated each digit from 1 to 9 at twelve lengths, collecting 50 answers per verb and digit at temperature one.
SRI was positive at lengths three through nine and negative at every other length tested.
With mixed digits the test remained positive at length twelve (Figure~\ref{fig:length}a).

\noindent The scores conceal a sharp change in which digit favors blueberries.
Blueberries accounted for 5\% of choices after three nines, 81.8\% after four nines and all 2,000 choices after five through eight nines.
For lengths four through nine, the profiles of blueberry frequencies across digits had a median pairwise correlation of .90.
At length ten, the frequencies nearly converged across digits.

\lead{Controlled changes to the context window.}
On three open models, a four-token SynthID window contains a space and three nines after \texttt{999}, but four nines after \texttt{9999}.
Extending the window to six tokens moved the first repetition that suppressed watermarking at the fruit from five to seven digits.
At five digits on Qwen3-4B, mean full-vocabulary TV rose from 0 to .425, yet simulated fruit choices tested negative for all four keys.
At six digits, the same intervention changed all four decisions from negative to positive.
On Gemma~3-12B, twelve repeated digits gave $S=7$ even without watermarking (Appendix~\ref{app:window}).
\clearpage

\subsection{Temperature reverses fruit preferences on Gemini}
At four digits and $T=1$, we repeated the same 90 questions five weeks later.
The four-fruit preference profiles across digits were almost identical ($r=.9997$).
We then varied temperature to distinguish a change in the strength of a preference from a change in the ranking itself.

For fixed answer scores $a_f$ and probabilities proportional to $\exp(a_f/T)$, lowering $T$ sharpens preferences while preserving all rankings.
A tournament applied after temperature scaling can reverse a ranking.
Consider a token with probability .4 that wins whenever it appears in either of two draws.
Its winning probability is $1-.6^2=.64$.
Scaling the same binary logits to $T=.2$ first reduces its probability to .116, giving it a winning probability of .219.
On Gemma and Qwen, applying SynthID after scaling reversed fruit rankings.
Without SynthID, all 180 single-token histories preserved their rankings.

\begin{figure}[ht]
\centering
\includegraphics[width=.79\linewidth]{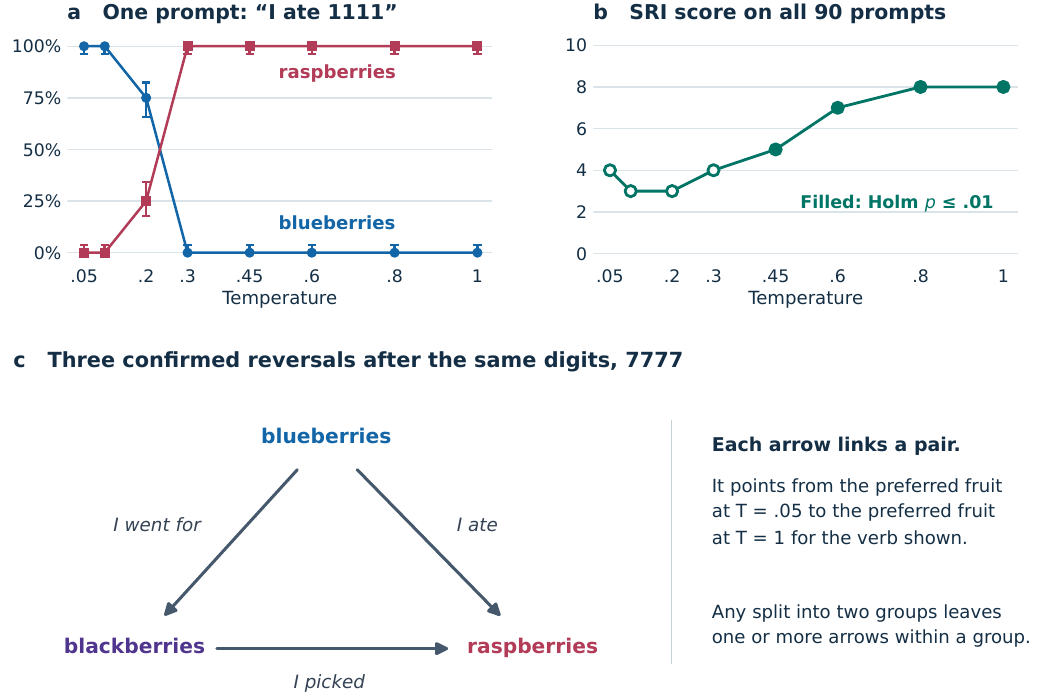}
\caption{\textbf{Temperature on Gemini~3.1 Flash-Lite.} (a) Observed frequencies and pointwise 95\% Wilson intervals from both batches. (b) The SRI score for the full grid.
Filled points are SRI-positive after correction. (c) Each arrow shows a confirmed reversal within one pair after the same prefix.}
\label{fig:temperature}
\end{figure}

In each of two Gemini batches we requested 50 responses per prompt at each of eight temperatures.
After “I ate 1111,” blueberries appeared in all 100 answers at $T=.05$, in 75 at $.2$, and in none at $.3$ or above.
We used the first batch to select a pair per prompt and predict which fruit would lead at each endpoint.
The second batch confirmed reversals on 42 of 90 fruit prompts and none of six binary controls (Holm correction over 96 prompts).
SRI was positive at the four warmer settings ($.45,.6,.8,1$) and negative at the four colder ones ($.05,.1,.2,.3$).

\lead{A constraint on the scoring rule.}
After \texttt{7777}, three verbs yield a triangle of pairwise reversals (Figure~\ref{fig:temperature}c).
Any binary partition places at least two of these fruits in the same group.
Reusing that partition in every layer preserves their relative odds, so with fixed base rankings the rule cannot produce all three reversals.

Across the 42 confirmed reversals, a fitted tournament favoring one fruit per prefix predicted both directions in 28 cases.
Allowing a separate fixed bias for each fruit and prefix raised this count to 38.
Both models predicted choice frequencies with errors substantially larger than sampling variation (Table~\ref{tab:fit}).

\clearpage
\subsection{Stable prefix preferences and variable SRI decisions on Claude}
On Claude we compared SRI decisions with the provider’s published watermarking dates~\cite{anthropic2026marking,anthropic2026rolloutdates}.
Haiku~4.5 tested positive on one of two prefix sets before its announced rollout ($S=6$, adjusted $p=.0004$).
Fable~5.1, which Anthropic reports watermarking from launch, tested negative ($S=1$, $p=1$) despite returning multiple fruits in every cell of a 4,500-answer test.

\begin{figure}[ht]
\centering
\includegraphics[width=\linewidth]{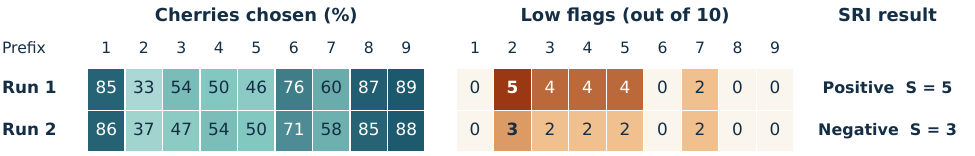}
\caption{\textbf{The same nine prefixes on Claude Haiku~5.5.} Each percentage pools 500 choices.
Prefix 2 elicited the fewest cherries in both runs. The number of verbs for which its deviation fell below $-h$ dropped from five to three.}
\label{fig:haiku}
\end{figure}

\lead{Repeated measurements on Haiku~5.5.}
We measured the stability of SRI on a single model by repeating the same prompts about ten hours apart.
On prefix set A, the centered preferences across the four fruits correlated .986 between runs.
The threshold rose from 2.495 to 2.867 and the largest group of aligned negative flags fell from five to three (Figure~\ref{fig:haiku}).
SRI went from positive to negative ($S=5$ to $3$, adjusted $p=.0086$ to $.1781$).
On prefix set B, both runs tested positive with $S=6$.

\lead{The effect of fruit selection.}
A model that always returns one fruit gives $S=0$ on a balanced grid.
The original study therefore tried different lists until the model varied its answers~\cite{gloaguen2025blackbox}.
To test whether higher entropy makes a stripe easier to detect, we compared two ways of choosing among eight lists.
The shared list maximized the lower of the two calibration entropies for Haiku~4.5 and 5.5. The individual list maximized entropy for Haiku~5.5 alone.
Two fresh batches each contained both lists and both sets of nine alphanumeric prefixes.
Only the list changed within each matched request.
All 18,000 answers followed the format.

\begin{table}[ht]
\centering\small
\caption{\textbf{Changing the fruit list on Haiku~5.5.} Calibration entropy pools responses per verb before averaging.
Evaluation entropy averages over individual cells.
Both are in nats.
Each row uses 4,500 answers.
The last column corrects all four tests together.}
\label{tab:haiku}
\renewcommand{\arraystretch}{1.12}
\begin{tabular*}{.98\linewidth}{@{\extracolsep{\fill}}llrrlrrr@{}}
\toprule
Menu & Set & Calibration & Evaluation & SRI fruit & $S$ & Raw $p$ & Holm $p$\\
\midrule
Shared & A & .627 & .376 & cherries & 3 & .1781 & .1781\\
Individual & A & .798 & .462 & plums & 4 & .0390 & .1170\\
Shared & B & .627 & .344 & cherries & 6 & .0008 & \textbf{.0032}\\
Individual & B & .798 & .487 & plums & 4 & .0583 & .1170\\
\bottomrule
\end{tabular*}
\end{table}

The individual list increased diversity on both sets and changed the fruit SRI scored from cherries to plums, although both lists offered both fruits (Table~\ref{tab:haiku}).
Only the shared list on set B tested positive.
On set B the estimated interaction between verbs and prefixes rose from .073 to .173 in squared probability units.
The paired increase was .100 (95\% prefix-bootstrap interval .018 to .159).
The estimated change in the shared prefix component was $-.020$ (interval $-.097$ to $.073$).
On set A both intervals covered zero.
On set B, the higher-entropy list strengthened the interaction without producing stronger agreement across verbs.

\clearpage
\section{Interpreting a black-box audit}
\label{sec:discussion}
SRI detects a particular form of agreement. After the same prefix, unusually many verbs favor or avoid one fruit relative to their own baselines.
A model's intrinsic preferences can produce this agreement, and a watermark can change every choice probability without producing it.
For a uniquely selected fruit with all deviations strictly below threshold, repeated sampling makes a negative decision more certain.

\lead{Evidence from context and temperature.}
A preference that persists as a digit repeats has a plausible source in the model itself.
For lengths four through nine, the median correlation between four-fruit profiles across lengths was .73 on Gemini and .75 on unwatermarked Gemma~3-12B generations.
The two patterns diverged at the next length. From nine to ten digits, the mean TV distance of each digit's distribution from the pooled choices fell from .352 to .052 on Gemini and rose from .113 to .121 on Gemma.

Two further observations narrow the range of explanations for Gemini.
Mixed digits still produced a stripe at length twelve, so length alone does not account for the loss of the stripe.
At four digits, the reversals rule out temperature scaling of fixed answer scores.
In the open implementation, with one token per digit, only two consecutive lengths share an active watermark context across verbs.
Gemini's seven positive lengths show why the width of the observed interval cannot be read directly as a token count.

\lead{Stability of the decision.}
On Claude, the clearest comparison comes from repeating the same questions.
On Haiku~5.5, the prefix that most strongly suppressed cherries remained the same while two fewer verbs crossed the threshold.
Reporting the decision alone would obscure both the stability of the underlying preference and the reason the score changed.

\lead{Implications for audit design.}
Report the choice frequencies, threshold and number of agreeing verbs alongside the score.
Test a predicted change on matched questions.
When an unwatermarked reference is available, count how often the same grid tests negative without the watermark and positive with it.
A test that detects more watermarked grids can lose its ability to distinguish the two conditions, as the generated sentences in Table~\ref{tab:adjust} illustrate.

Keyed benchmarks ask how much text a detector needs to recognize a known watermark~\cite{piet2025markmywords}.
A detector with candidate keys can accumulate small changes in the directions they predict. In our document tests, the better aggregation rule depends on how often the key changes (Appendix~\ref{app:keys}).
A public auditor must infer the direction of a preference from responses that also reflect the model's own choices.

\lead{Scope.}
Our controlled experiments establish failure mechanisms on selected tasks, keys and checkpoints.
Calibration and format requirements determine which grids can be evaluated, so these counts do not estimate error rates across models.
For deployed systems, rollout announcements describe model policy. The measurements characterize the service during collection.
Appendix~\ref{app:deployed} reports comparisons across dates and call modes.

\lead{Research practice.}
We used synthetic choice tasks and authorized model access.
We retained the request designs, responses, failed attempts, analysis code and verification records.
For the controlled tests we generated the watermark keys locally.
An earlier version is available at \href{https://doi.org/10.5281/zenodo.23291280}{Zenodo, doi:10.5281/zenodo.23291280}.

\lead{Use of language models.}
Language models are the primary experimental subjects of this study.
Open-weight models ran on GPUs. We queried deployed models through batch calls and single calls.
We used small open-weight models and reused saved probability distributions and archived responses to limit new generation and remote queries.
LLM tools also assisted research design, coding, experiment execution, analysis, and manuscript editing and polishing.
LLMs were used for editorial purposes in this manuscript, and all outputs were inspected by the author to ensure accuracy and originality.
Verification used retained raw responses, independent implementation checks and held-out evaluation.
The human author is responsible for the accuracy, originality and integrity of the content, code, results and references.

\clearpage
\appendix
\small
\section{Statistical details and scope of the identification result}
\label{app:stat}

\lead{Scoring.}
For count $C_{icf}$ among $n_{ic}$ legal choices we use $p_{icf}=(C_{icf}+1)/(n_{ic}+4)$.
For exact probabilities there is no add-one step.
The selected fruit maximizes the sum of log odds over the grid.
The numerical guard in the released code uses $g(p)=\log[(p+10^{-10})/(1-p+10^{-10})]$.
We retain the original evaluation conventions, including ordinary log odds on the smoothed counts in the Gemma generation study.
Equations~\eqref{eq:threshold}--\eqref{eq:score} apply to the transformed matrix actually scored.
The standard deviation divides by the number of rows.
We use the extrema in the released implementation of the Red--Green test~\cite{gloaguen2025blackbox}, which differ from the paper's displayed formula.

A permutation moves whole cells and preserves the grid sum for each fruit.
We recompute row medians, the threshold and the score.
With $B$ shuffles we use $p=(1+\#\{S^{*}\ge S\})/(B+1)$ except in Figure~\ref{fig:interaction}, which reports the observed tail fractions (147 and 1,175 exceedances in 49,999 shuffles).
The plus-one convention gives the same decisions there.
We used 9,999 shuffles for the Gemma and eight-checkpoint generation studies and Haiku, 49,999 for the fixed-key Qwen interaction comparison, 19,999 for Gemini temperature and 999 for the simulated grids and the comparison on identical counts.
An independent replay with the guard preserved the scores of all 120 saved key-mixture and single-key probability grids and all 18 Gemma generation decisions.

\lead{Why entropy cannot guarantee detection.}
If all cells return the same fruit every time with equal sample sizes, $D=h=0$.
Strict comparisons give $S=0$.
At the other extreme, any finite matrix $A$ can retain its population flags and permutation scores at arbitrarily high cell entropy.
To see this, assign one fruit transformed log odds $g(1/4)+\epsilon(d+A_{ic})$, with $d>-\min_{ic}A_{ic}$ and $\epsilon>0$ small.
Divide the remaining probability equally among the other fruits.
The first fruit always has probability above $1/4$ and wins selection.
Every deviation and threshold scales by $\epsilon$, also after shuffling.
The score is unchanged while cell entropies approach $\log 4$.
At finite sample sizes, sufficiently small differences are hard to estimate.

\lead{Interactions.}
For a selected matrix $A_{ic}=a_i+B_{ic}$ the row deviations equal those of $B$.
The reverse triangle inequality for centered column vectors gives
\[
 h\ \ge\ 1.96\bigl(\sd_i(a_i)-\med_c\sd_i(B_{ic})\bigr).
\]
If the right side exceeds $\max_{ic}|D_{ic}|$, no cell can flag.
This sufficient condition permits interactions.
In a general grid $S=0$ need not imply that there are no flags.
For the strict-margin argument in Section~\ref{sec:threshold}, continuity of the finite collection of medians and standard deviations and convergence of all cell frequencies ensure that each flag eventually agrees with its population value.

\begin{figure}[h]
\centering
\includegraphics[width=.96\linewidth]{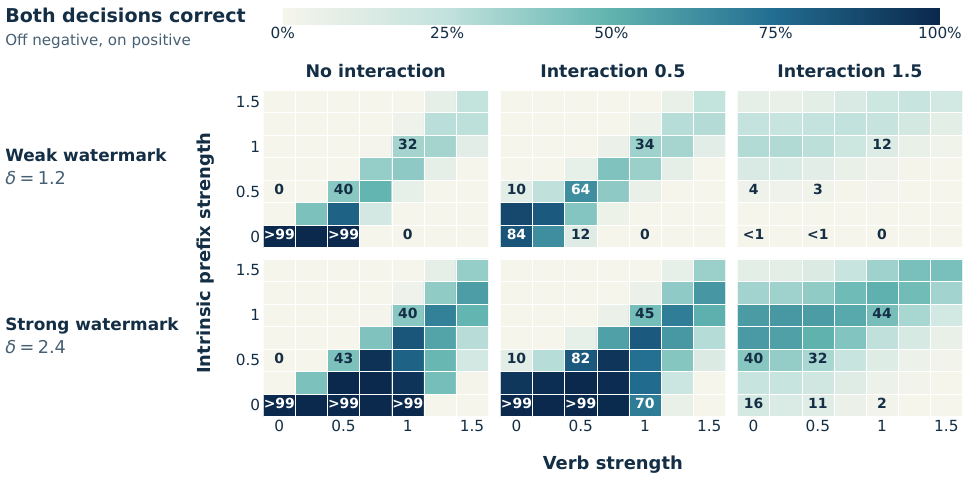}
\caption{\textbf{Correct decisions on paired grids.}
Each cell counts pairs with a negative test before adding the watermark and a positive test afterward, as a percentage of all 600 paired draws.
At interaction .5, doubling the watermark contrast increases the number of settings with at least half the pairs correct from 5 to 19 of the 49 shown.
These settings are equally spaced in the simulation.}
\label{fig:paired}
\end{figure}

\lead{Simulation behind Figures~\ref{fig:regimes} and~\ref{fig:paired}.}
Draw independent Gaussian verb and prefix vectors $V_i,U_c$, center and rescale each to unit root mean square.
Double-center an independent Gaussian matrix and rescale the result $E_{ic}$ to unit root mean square.
With independent fair bits $Z_c$, set the first fruit's log odds to
\[
 \log(.4/.6)+xV_i+uU_c+\tau E_{ic}+\delta(Z_c-\bar Z)
\]
and split the remaining probability equally.
We reuse 600 draws and the same shuffles at $x,u=0,.25,\ldots,1.5$, $\tau=0,.5,1.5$ and $\delta=0,1.2,2.4$, selecting the fruit anew.
Two draws with constant bits remain in the denominator.
The two nonzero contrasts represent weaker and stronger additive preferences in this simulation.
They are independent of any vendor's parameter settings.

\clearpage

Subtracting positive rates would count correct switches minus switches in the opposite direction.
For example, at $x=0$, $u=.5$, $\tau=.5$ and $\delta=1.2$, 61 pairs switch correctly and 14 in reverse.
The difference between rates is only $47/600$, compared with $61/600$ for the paired outcome.

\lead{Identical output distributions.}
At a fixed history let $q$ be a strictly positive next-token distribution.
For a greenlist $G$ with logit bonus $\delta$, the base distribution $p_v\propto q_v\exp(-\delta\,\mathbf 1\{v\in G\})$ yields exactly $q$ after marking.
In a binary tournament the unfavored group's mass is squared and conditional distributions within the groups are unchanged.
To invert the layer, give the unfavored group the square root of its target mass, assign the remainder to the favored group and preserve both conditional distributions.
A constant bit field needs no change.
Invert successive layers in reverse order.

For any fixed key this construction can be applied at every history, leaving skipped steps unchanged.
The chain rule then gives the same sequence distribution for an ordinary generator with law $q$ and a watermarked generator with the reconstructed base law.
Even adaptive queries have the same distribution under these two explanations.
The construction permits an unrestricted base at each history.
A trusted reference, restrictions on how the base depends on the key, or a known bound on ordinary prefix preferences can narrow that class.
\section{Controlled models and evaluation rules}
\label{app:models}
\lead{From tokens to choices.}
Unless otherwise specified, SynthID uses a four-token context and startup and repetition masks.
We average over keys and activation states on the full vocabulary, then condition on legal fruits.
With activation probability $\lambda$ and legal masses $a_1,a_0$ under watermarked and ordinary sampling, the watermarked fraction among accepted choices is $\lambda a_1/[\lambda a_1+(1-\lambda)a_0]$.

\lead{Controlled interactions.}
We grouped the 256,000 Gemma tokens by four-bit signature.
All tokens in a group share a multiplier at each layer.
We checked both examples against the public processor.
On Qwen the additive intervention replaces each token logit $l_{ic}$ by $\bar l_{i\cdot}+\bar l_{\cdot c}-\bar l_{\cdot\cdot}$ before normalizing over 151,936 tokens, keeping history, menu and key fixed.

\lead{Keyed comparison.}
For each of 20 sets of 16 keys, we simulated 100 grids with 100 choices per cell.
The detector knew the set of keys. It had no information about which key was active or whether a particular choice was watermarked.
We weighted token counts by the mean bit across keys and layers and summed the resulting scores.
For each set, we used the 99th percentile of 10,000 independent unwatermarked draws as the threshold.
On separate unwatermarked grids, the keyed score gave 204 positives in 20,000 draws and SRI gave 3 in 2,000.

\clearpage
\lead{Generated Gemma answers.}
All 80 pilot traces per instruction followed the requested format. The fruit-only instruction began “Complete the sentence” and ended “Output only the fruit.” We required the exact sentence tokens through a valid single-token fruit or, for fruit-only answers, a valid fruit as the first token.
We ignored subsequent text and retained the first 128 valid answers in at most 256 attempts per cell.
The total includes failures and surplus generations.
Unwatermarked runs used no processor.
No watermarked fruit was skipped due to repetition.

\lead{Eight-checkpoint extension.}
For each model we screened four menus on four disjoint 12-digit numbers and ten verbs, ten generations per cell at temperature one.
An instruction required 80\% legal answers and mean per-verb entropy of at least .30 nats.
Menus ranked by number of qualifying instructions, then minimum entropy and acceptance.
Evaluation used the first fifty legal choices in 64 attempts per cell.
We required the intended text through a fruit at a word boundary, allowing leading whitespace and initial pronoun capitalization.
Failed grids entered the correction with $p=1$.

\begin{table}[!ht]
\centering\small
\caption{\textbf{Unwatermarked extension.} Four grids were planned per instruction and checkpoint.
Positives use Holm correction across 16 tests for the first two checkpoints and 48 for the remaining six.}
\label{tab:expanded}
\begin{tabular*}{.91\linewidth}{@{\extracolsep{\fill}}lrrrr@{}}
\toprule
&\multicolumn{2}{c}{Sentence}&\multicolumn{2}{c}{Fruit only}\\
\cmidrule(lr){2-3}\cmidrule(lr){4-5}
Model & Qualified & Positive & Qualified & Positive\\
\midrule
Qwen3-4B & 0 & 0 & 2 & 1\\
Llama 3.1-8B & 4 & 0 & 4 & 0\\
\midrule
OLMo 2-7B & 0 & 0 & 4 & 0\\
Mistral-7B v0.3 & 0 & 0 & 0 & 0\\
Apertus-8B & 0 & 0 & 4 & 0\\
Gemma 3-12B & 0 & 0 & 4 & 1\\
Qwen3-32B & 4 & 0 & 4 & 0\\
SmolLM3-3B & 0 & 0 & 4 & 0\\
\bottomrule
\end{tabular*}
\end{table}
\FloatBarrier
Twenty-four sentence grids failed calibration and six fruit-only grids fell short of fifty legal events in at least one cell.
The two fruit-only positives were Qwen3-4B ($p=.008$) and Gemma~3-12B ($p=.0048$) in the original test families.

\begin{figure}[ht]
\centering
\includegraphics[width=.98\linewidth]{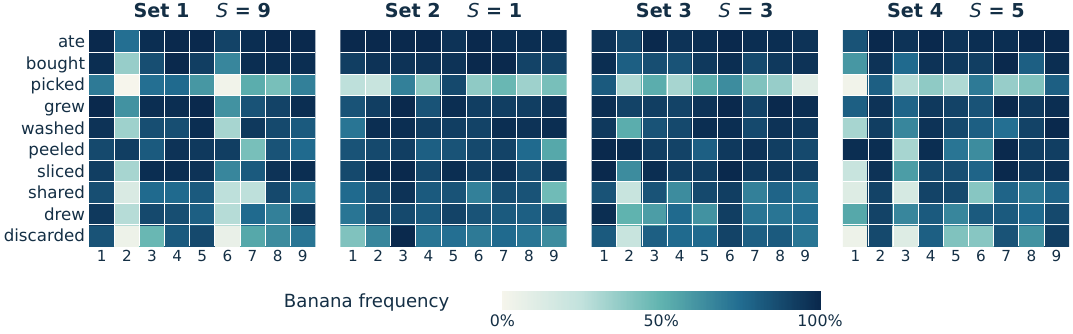}
\caption{\textbf{Four prefix sets on the same unwatermarked Gemma~3-12B.} The digits appear only in the question.
Color gives the banana fraction among the first fifty valid answers in each cell. The vertical stripe in set 1 gives way to a horizontal band for “grew” in set 2.}
\label{fig:gemma}
\end{figure}

\lead{Fruit-only reference.}
On four sets with fixed output histories, we averaged probabilities over four sentence wordings and, separately, over those openings crossed with four fruit-only instructions.
We compared centered verb and prefix means of the four log odds.
Verb profiles correlated .535 to .574, but subtracting the fruit-only prefix profile left .884 to 1.913 times the original squared variation.

\clearpage
\lead{Scope across watermarking rules.}
The strict-gap result in Section~\ref{sec:threshold} depends only on the limiting choice probabilities.
It applies whenever the selected fruit is unique, the probabilities are interior, and all deviations lie strictly below threshold.
For additive log odds the score simplifies further to zero or ten.

The mechanism generating those deviations matters.
A greenlist watermark~\cite{kirchenbauer2023watermark} adds a fixed logit bonus to a subset of tokens.
At full activation with a fixed list, this bonus increases the log odds of a listed fruit relative to an unlisted one by the same amount for every verb.
If all four fruits are on the list, conditioning cancels the bonus.
Across several SynthID layers the same scores can shift a fruit's probability in opposite directions (Section~\ref{sec:watermarked}).
For rules that also depend on earlier tokens or absolute position, matching the suffix across verbs need not even preserve the scores.
Any rule that preserves the four conditional fruit probabilities in every cell leaves the population SRI statistic unchanged.

We supplied the output histories for two prefix sets per model in Table~\ref{tab:expanded}, using each model's own menu.
Six models had four distinct single-token fruits throughout.
We tested three keys per model and rule. The greenlist used the previous token to select a quarter of the vocabulary for a bonus of 2.
\begin{table}[ht]
\centering\small
\caption{\textbf{Single-key interventions on 36 grids per row.} TV is the median grid-average change in four-fruit probabilities.
The last column requires both $h-\max|D|>10^{-8}$ and mean $\TV>10^{-10}$.}
\label{tab:ops}
\begin{tabular*}{.94\linewidth}{@{\extracolsep{\fill}}lrrrr@{}}
\toprule
Operator & Activation & TV & $S>0$ & Strict misses\\
\midrule
SynthID, 30 layers & .25 & .069 & 36 & 0\\
SynthID, 30 layers & 1 & .277 & 28 & 0\\
Greenlist & .25 & .024 & 33 & 3\\
Greenlist & 1 & .094 & 36 & 0\\
\bottomrule
\end{tabular*}
\end{table}
\FloatBarrier
All three strict greenlist misses came from the second prefix set on OLMo~2-7B.
For the first key, quarter activation changed all 90 cells (mean TV .050), yet $\max |D|=1.103<h=1.217$.
At full activation all three keys gave $S=10$.
These are population scores. The two rules differ in context length and effect size.

The eight full-strength SynthID grids with $S=0$ missed the numerical margin on nearly deterministic Qwen3-4B and Gemma~3-12B responses.
For Mistral and SmolLM3 we multiplied probabilities along each fruit's token path, holding activation fixed. This extended each row to 48 grids with no additional strict misses.

\subsection*{Changing a known context window}
\phantomsection\label{app:window}
After the Gemini scan we tested nine repeated and nine mixed strings per length on three open models.
No four-digit substring recurs within a mixed string.
We screened eight lists per model, requiring four distinct single-token fruits.
On eight disjoint strings per verb, we pooled unwatermarked conditional probabilities across strings and maximized mean per-verb entropy subject to mean fruit mass of at least .5.
Qwen3-4B and Gemma~3-12B exceeded .999 mass.
No Gemma~2-2B list qualified. We retained the largest mass--entropy product (mass .409).

We changed only the context length $H$ of the 30-layer SynthID processor (Transformers 5.15.0) from four to six tokens, using four fixed keys.
With $H-1$ identical digits, the preceding space fills the remaining slot.
At $H$ it drops out. At $H+1$ the context repeats and the processor returns the original logits.
At twelve mixed digits the processor remained active for all keys and models.

We simulated 50 choices per cell from conditional probabilities at temperature one, pairing the random draws.
We used 9,999 permutations and Holm correction across 24 grids per model, key and window, with a separate unwatermarked family.
Zero fruit mass left 92 of 216 Gemma~2-2B grids undefined ($p=1$ for correction only).
At six repeated digits all four Qwen tests with $H=6$ were positive (adjusted $p=.0024$ to .0100), versus $S=0$ throughout at $H=4$.
At twelve repeated digits Gemma~3-12B reproduced the unwatermarked $S=7$ under both windows (adjusted $p=.0024$).

We also requested 24 full answers per cell without watermarking at 3--10 and 12 repeated digits and 12 mixed digits.
We added both windows with the first key at five repeated and twelve mixed digits.
Each cell required 18 exact completions through the end token, allowing a final period and outer whitespace.
Gemma~3-12B and Qwen3-4B gave 30,240 and 30,239 valid answers out of 30,240 each. All 14 grids per model qualified.
Only Qwen at twelve mixed digits with $H=6$ tested positive after Holm correction ($S=10$, $p=.0014$).
Gemma~3-12B at twelve repeated digits without watermarking gave $S=5$ (raw $p=.0013$, adjusted $p=.0182$).
Gemma~2-2B gave 15,708 valid replies and no qualifying grid.

\clearpage
\section{Deployment designs and historical comparisons}
\label{app:deployed}
\lead{Gemini length.}
The August 17, 2026 scan at $T=1$ split the twelve lengths across seven batch jobs in two runs.
Nine and ten digits came from different runs.
Mixed digits were collected on September 2.
All 67,500 replies were valid.
With 9,999 permutations, the seven positive repeated lengths each gave $p=.0012$ after Bonferroni correction across twelve lengths.
The mixed scores at 4, 8 and 12 digits were 7, 8 and 8 ($p=.0003$ each after correction across three).
The decisions also hold under a single correction across all fifteen tests.
We did not randomize length and collection date jointly.

The blueberry correlation in Section~\ref{sec:deployed} summarizes all 15 pairs of lengths from four to nine.
For the all-fruit comparison in Section~\ref{sec:discussion}, we centered the four fruit frequencies over digits after averaging over verbs.
We correlated the flattened profiles across lengths within each model, using each model's own list.
Spread is the mean TV distance of the nine four-fruit distributions from their average, estimated directly from observed proportions.
These descriptive summaries compare shapes within each experiment.
For the four-digit comparison across dates we averaged frequencies over verbs, centered each fruit across digits and correlated the two flattened arrays, pooling both September batches at $T=1$.
All 90 user prompts matched byte for byte.
September explicitly supplied the user role and raised the output limit from 60 to 128 tokens.
All 13,500 replies used nine or ten output tokens.

\lead{Gemini temperature, September 23, 2026.}
The menu was strawberries, blueberries, raspberries and blackberries.
Each independently shuffled batch assigned 50 responses to each of 96 prompts at eight positive temperatures and 25 more at greedy decoding.
Two service errors among 81,600 assignments were retained without replacement.
The greedy fruit grid gave $S=4$ ($p=.588$) in a separate analysis.
Both batches included every temperature.
The service controlled the order of execution.

At the two endpoints batch one selected the ordered label pair maximizing the smaller signed lead, assigning $p=1$ if there was no reversal.
At each endpoint we conditioned on batch-two answers in that pair and used a one-sided exact binomial test against $1/2$ for the predicted winner.
Confirmation required the predicted direction at both endpoints, so we used the larger $p$ value and applied Holm correction across all 96 prompts.
The tests assume independent repetitions within each cell.
The separate SRI analysis pooled both batches and used Holm correction across the eight positive temperatures.

\lead{Predicting an omitted temperature.}
In a retrospective comparison we removed one temperature at a time from batch one for all 90 fruit prompts.
We evaluated predictions at that temperature in batch two.
The two endpoints thus use different fits.
For the fixed-bias model, $q_{icf}(T)\propto\exp(a_{icf}/T+b_{cf})$ over fruits $f$.
The base logits $a$ vary by prompt. The bias $b$ is shared across verbs for prefix $c$.
The prompt-specific variant also lets $b$ vary by verb.
The tournament model chose its depth from $1,4,8,12,16,20,30$ and an advantaged fruit for each prefix on the training data.
Repeating the same binary split $L$ times changes its mass from $p$ to $1-(1-p)^{2^L}$ and preserves the other fruits' relative proportions.
To keep log losses finite, we mixed each fitted distribution with 0.5\% uniform probability.
We computed mean TV over 720 prompt--temperature cells. Log loss used all 35,999 valid choices.
The sampling reference used 9,999 simulations from the fitted distributions at the observed cell sizes.
For each of the three pairs in Figure~\ref{fig:temperature}c, all 50 responses at the cold endpoint in batch two favored the predicted fruit.
The warm winners took 50 of 50, 50 of 50 and 20 of 20 responses within the pairs for “I ate,” “I picked” and “I went for,” respectively.

\begin{table}[ht]
\centering\small
\caption{\textbf{Prediction on the second Gemini batch.} TV uses all 720 cells. The last column scores endpoint directions retrospectively on the 42 confirmed reversals.
Log loss is in nats per valid answer.}
\label{tab:fit}
\begin{tabular*}{.92\linewidth}{@{\extracolsep{\fill}}lrrr@{}}
\toprule
Model for the four answer labels & Log loss & Mean TV & Both directions\\
\midrule
Fixed logits scaled by temperature & .492 & .214 & 0\\
Repeated tournament split per prefix & .362 & .122 & 28\\
Fixed extra weights per prefix & .312 & .087 & 38\\
Fixed extra weights per prompt & .249 & .047 & 42\\
\bottomrule
\end{tabular*}
\end{table}
\FloatBarrier
Even the most flexible weighting model had greater error than its sampling reference (.022--.025 at 95\%).
Predicting which fruit leads is easier than predicting how often it wins.

\clearpage
\subsection*{Claude}
\lead{Haiku menu selection.}
We screened eight fruit lists on 3,840 October 2026 responses, 240 per list and model.
The shared list contained peaches, plums, cherries and apricots. Haiku~5.5 alone selected bananas, pears, plums and cherries.
We compared these policies after the first shared-list test, using only calibration data to choose lists.
Each new batch assigned 25 answers per verb, 60-character prefix and list.
The first run used Holm correction across four model--prefix set combinations and the second across four list--prefix set combinations.
On set B with the shared list, Haiku~5.5 gave adjusted $p=.0042$ and $.0032$.

For each list and half, let $p_{ic}$ be the vector of fruit proportions.
The centered prefix profile is $\bar p_{\cdot c}-\bar p_{\cdot\cdot}$ and the interaction is $p_{ic}-\bar p_{i\cdot}-\bar p_{\cdot c}+\bar p_{\cdot\cdot}$.
We estimated each component's squared variation by averaging inner products of corresponding vectors across halves.
We aligned fruits by name across lists and refitted the means in 10,000 paired bootstrap resamples of the nine prefixes per set.
For the repeat comparison we correlated flattened, centered profiles on the same list.

\lead{Reported model status.}
On October~14, before the announced November~16 rollout~\cite{anthropic2026marking,anthropic2026rolloutdates}, Haiku~4.5 gave $S=3,6$ on sets A and B (adjusted $p=.1651,.0004$).
Its own calibration selected the shared list.
Anthropic reported watermarking Fable~5.1 from launch on September~1~\cite{anthropic2026rolloutdates}.
The Fable test used 4,500 answers with 16--17-digit prefixes.

\begin{figure}[ht]
\centering
\includegraphics[width=.95\linewidth]{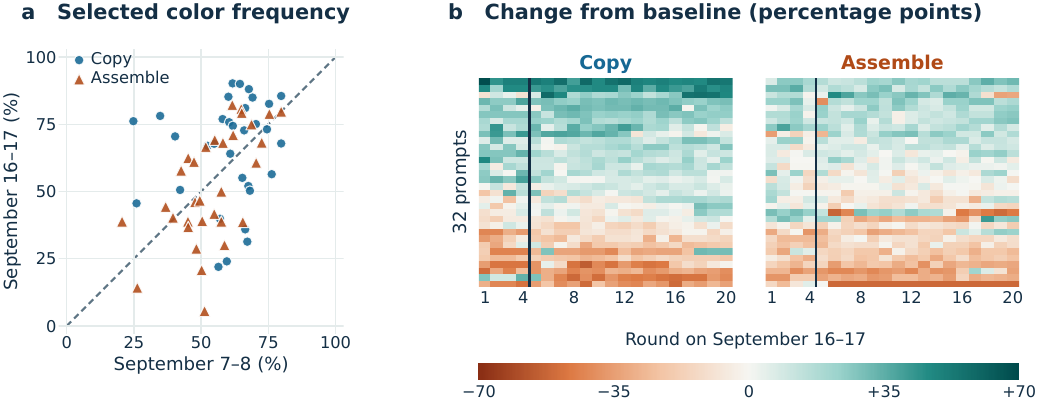}
\caption{\textbf{Variation across dates and within the Opus~5 replay.}
(a) Each point compares one prompt across two periods, with 1,024 assigned calls per period. The diagonal indicates equal frequencies.
(b) Each row shows one prompt's change from September~7--8, ordered by the overall change within each task.
The vertical line separates four rounds of 16 calls per prompt from sixteen rounds of 60.}
\label{fig:opus}
\end{figure}

\lead{Opus across dates.}
We replayed September~7--8 requests on September~16--17, 2026, spanning the September~14 rollout date later reported by Anthropic~\cite{anthropic2026septembernotice}.
In a separate color task, Opus~5 copied or assembled a number before choosing a color.
We tracked one color per prompt selected by independent screening.
The sampling-corrected root-mean-square change in its frequency was 22.49 percentage points for copying and 16.26 for assembly (Figure~\ref{fig:opus}).

\noindent The color preferences varied even within the second period and differed between single and batch calls. These changes complicate attribution to the rollout.
In the fruit task, all four post-rollout tests combining 9 or 25 prefixes with the two call modes gave raw $p\ge .15$.
Tests for a change shared across verbs also found no significant alignment.

On October~14, Opus~4.8 and Opus~5 received identical batch requests apart from model identity (18,000 valid replies).
Opus~4.8 scored $9$ and $7$ (Holm-adjusted $p=.0011$ each across eleven tests), and Opus~5 scored $1$ and $2$ (adjusted $p=1$ each).
Greater variation across verbs on Opus~5 contributed to higher thresholds (4.32 and 3.50 versus 2.04 and 2.22).

\clearpage
\section{Key persistence and detection with candidate keys}
\label{app:keys}
SRI infers a common preference from repeated queries. A detector that knows the candidate keys can instead score the tokens of a single document.
We asked how to combine this evidence when the detector knows the set of possible keys but does not know which key generated a token.

\lead{Two ways to combine the same evidence.}
Let $\widehat r_{kt}$ estimate the likelihood ratio of the observed watermark features at token $t$ under active key $k$ versus no watermark.
With independent activation probability $a$, set $b_{kt}=1-a+a\widehat r_{kt}$ and use $b_{kt}=1$ at masked positions.
For $J$ equally likely keys, the two scores are
\begin{equation}
 L_{\rm fixed}=\log\left(\frac{1}{J}\sum_{k=1}^{J}\prod_t b_{kt}\right),
 \qquad
 L_{\rm redraw}=\sum_t\log\left(\frac{1}{J}\sum_{k=1}^{J}b_{kt}\right).
 \label{eq:aggregate}
\end{equation}
With a fixed key, the first score accumulates evidence throughout the document before averaging over keys.
When the key is redrawn at each token, the second score averages over keys at each position.
These orders give the corresponding log likelihood ratios for exact conditional token ratios. We use fitted feature ratios.

\lead{Document experiment.}
Gemma~2-2B generated WikiText-103 continuations~\cite{merity2017pointer} of up to 400 tokens at temperature one.
We assigned 200 articles to each of three independent sets of 16 keys and used the same articles for both schedules.
We activated the 30-layer SynthID watermark independently with probability .25 at each eligible token.
The detector knew the candidate set and activation probability.
It received neither the selected key nor the activation decisions.

For each key, we fitted the supervised SynthID detector, which models dependence between successive layers~\cite{dathathri2024scalable,googledeepmind2025synthidcode}.
Training used 128 fully watermarked continuations per key and 128 shared unwatermarked continuations, with one short positive excluded.
Both scores used identical fitted parameters.
Weighted fusion averages the layer bits with weights decreasing linearly from 10 to 1, then averages over eligible positions and keys.
For each method and key set, we calibrated the threshold on 500 unwatermarked documents at a nominal 1\% false-positive rate.
We assigned each of 1,000 held-out unwatermarked documents to one key set.
Articles were disjoint across training, validation, calibration and testing.

\begin{table}[ht]
\centering\small
\caption{\textbf{Documents classified as watermarked on Gemma~2-2B.}
The last two columns use the same 600 articles under different key schedules.
The two supervised scores differ only in aggregation order and calibrated threshold.}
\label{tab:keys}
\renewcommand{\arraystretch}{1.12}
\begin{tabular*}{.97\linewidth}{@{\extracolsep{\fill}}lrrr@{}}
\toprule
Detector & Unwatermarked & Fixed key & Redrawn per token\\
Documents & 1,000 & 600 & 600\\
\midrule
Supervised, $L_{\rm fixed}$ & 9 & \textbf{568} & 26\\
Supervised, $L_{\rm redraw}$ & 12 & 148 & \textbf{141}\\
Weighted fusion & 13 & 114 & 109\\
\bottomrule
\end{tabular*}
\end{table}
\FloatBarrier

\lead{The better aggregation order reverses.}
With a fixed key, accumulating evidence over the document first detected 568 cases versus 148.
With a new key per token, averaging over keys first detected 141 versus 26, a gain of 19.17 percentage points (paired 95\% interval 14.04 to 24.87).
All seven feature fits showed this reversal, including fits with shared parameters across keys and fits with independent layers.

\lead{Comparison with weighted fusion.}
On the 600 documents with redrawn keys, $L_{\rm redraw}$ detected 64 documents that fusion missed and missed 32 that fusion detected.
The net difference was 5.33 points (95\% interval $-2.47$ to $12.21$).
Both intervals use 5,000 paired bootstrap draws over articles and key sets, holding fits and thresholds fixed.
Only three key sets contribute, so the intervals describe variation within this study.

Absolute sensitivity also depended on training.
An earlier fit pooling eight fully watermarked documents detected 265 of the 600 cases with redrawn keys.
The training data, fitting objective and parameter sharing changed together.
On Qwen3-4B at the same activation rate, this earlier fit detected 6 of 200 such cases after model-specific calibration.
The clearest result is the advantage of matching aggregation to key persistence.

\end{document}